\ifdefined\pdfminorversion\pdfminorversion=7\relax\fi
\documentclass[11pt]{article}
\usepackage[preprint]{acl}
\usepackage[T1]{fontenc}
\usepackage[english]{babel}
\usepackage{times,latexsym,microtype,graphicx,booktabs,amsmath,amssymb,url}
\usepackage{array,multirow,xcolor,colortbl,algorithm,algpseudocode}
\newcommand{\method}{\textsc{ConciseQuant}}
\newcommand{\R}{\mathbb{R}}
\newcommand{\W}{\mathbf{W}}
\newcommand{\uvec}{\mathbf{u}}
\newcommand{\tvec}{\mathbf{t}}
\newcommand{\rmat}{\mathbf{R}}
\newcommand{\closemark}{\texttt{</think>}}

\definecolor{oursbg}{RGB}{252,242,235}
\definecolor{secbg}{RGB}{245,242,247}
\definecolor{gaincol}{RGB}{18,118,62}
\newcommand{\oursrow}{\rowcolor{oursbg}}
\newcommand{\secrow}{\rowcolor{secbg}}
\newcommand{\ctable}[1]{\centering\footnotesize\setlength{\tabcolsep}{#1}\renewcommand{\arraystretch}{1.14}}
\newcommand{\up}{$\uparrow$}
\newcommand{\dn}{$\downarrow$}

\title{ConciseQuant: Suppressing Redundant Reflection in\\Post-Training Quantization for Reasoning Models}
\hypersetup{pdftitle={ConciseQuant: Suppressing Redundant Reflection in Post-Training Quantization for Reasoning Models}}
\author{Tong Shi \\
  {\normalsize State Key Laboratory of Complex \& Critical Software Environment, Beihang University} \\
  {\normalsize School of Artificial Intelligence, Beihang University} \\
  {\normalsize\texttt{shitong05@buaa.edu.cn}}}
\hypersetup{pdfauthor={Tong Shi}}

\begin{document}
\maketitle
\lefthyphenmin=3\righthyphenmin=3
\emergencystretch=1em

\begin{abstract}
Post-training quantization usually aims to reproduce a full-precision model's outputs. For reasoning models, this target includes redundant checks that low-bit inference can amplify. On MATH-500, W4A4 SpinQuant lengthens Qwen3.5-4B and 9B outputs by $26.2\%$ and $42.8\%$ and reduces strict accuracy by 9.4 and 9.8 percentage points. We introduce \method{}, which aligns predictions at reasoning boundaries with a BF16 teacher steered to discourage repeated verification. Predicting steering strength from the current activation turns the modified reconstruction target into a rank-one update $\W-\uvec\tvec^\top$. We jointly learn $\tvec$ and an orthogonal rotation $\rmat_1$ under simulated W16A4 quantization and fuse both before sequential GPTQ. Relative to SpinQuant, \method{} gains 8.2 and 7.2 accuracy points on MATH-500 while shortening outputs by $33.6\%$ and $36.4\%$, below even BF16 lengths. Across three models from 4B to 27B and five math benchmarks, it reduces tokens per correct answer by $10.6\%$--$55.7\%$ in all 15 comparisons. The exported W4A4 models use the existing SpinQuant inference path with no additional parameters or steering operations.
\end{abstract}

\section{Introduction}
\label{sec:intro}

\suppressfloats[t]
\begin{figure}[t]
  \centering
  \includegraphics[width=\columnwidth]{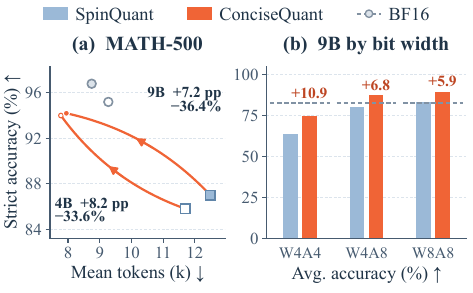}
  \caption{\textbf{Accuracy and output length.} (a) Arrows link W4A4 SpinQuant to \method{} for 4B (open) and 9B (filled). Percentages show changes in output length. (b) Bars show 9B accuracy averaged over five tasks. Dashed lines mark the corresponding BF16 means. We compute gains over SpinQuant in percentage points before rounding.}
  \label{fig:pareto}
\end{figure}

A reasoning model can derive a correct answer and then spend thousands of tokens checking it. Decoding cost depends on both the cost per token and the number of tokens generated. Quantization can lower the former while increasing the latter. On MATH-500, W4A4 SpinQuant raises the number of outputs that exhaust the 32,768-token budget from 21 to 61 on Qwen3.5-4B and from 14 to 63 on 9B. Strict accuracy falls by nearly ten points on both models.

Conventional post-training quantization (PTQ) seeks to preserve the original model's predictions~\citep{gptq,quarot,spin}. It has little incentive to distinguish a useful verification step from another pass over a solved problem. Online steering methods such as SEAL~\citep{seal} can intervene at paragraph breaks, but the serving system must detect those breaks and modify hidden states during decoding. \emph{Can we use a steered full-precision model as the calibration target and export a low-bit model that reasons more concisely on its own?}

Two observations suggest how to do this (Section~\ref{sec:motivation}). On 4B MATH-500, the frequency of “Wait” per 1,000 thinking tokens more than quadruples after quantization. At a paragraph break, the model can either advance the derivation or revisit a previous step. A single direction $\uvec$ in a late layer helps predict which comes next. An orthogonal rotation preserves the full-precision function, so it can influence these decisions only through quantization error. We give the model direct control over this component by subtracting $b\uvec^\top$ from the output $X\W^\top$ of one projection. Predicting the steering strengths $b$ from the input activations $X$ as $X\tvec$ lets us fold the intervention into the weight $\W-\uvec\tvec^\top$.

\method{} learns $\tvec$ together with the rotation $\rmat_1$ under simulated 4-bit activation quantization. The prefix loss rewards following the original derivation, while a steered BF16 teacher guides the next step at reasoning boundaries. After offline fusion and sequential GPTQ, inference uses the same Marlin INT4 operations as SpinQuant. On MATH-500, the resulting 4B and 9B models solve 41 and 36 more problems than SpinQuant while generating over a third fewer tokens (Figure~\ref{fig:pareto}a). At W4A8 and W8A8, the 9B model also exceeds BF16 in mean accuracy across five benchmarks (Figure~\ref{fig:pareto}b).

Our contributions are threefold.
\begin{itemize}
  \item \textbf{A behavioral target for PTQ.} We use a steered teacher at reasoning boundaries to discourage redundant checks while retaining next-token supervision on the original prefixes.
  \item \textbf{Steering through a single projection.} We derive a rank-one update from a boundary intervention and a linear strength predictor. The updated weight needs no online boundary detector or activation hook.
  \item \textbf{Quantization-aware joint calibration.} We optimize steering and rotation together under simulated A4 noise. Across three models and five math benchmarks, the exported W4A4 models reduce tokens per correct answer by $10.6\%$--$55.7\%$ relative to SpinQuant (Table~\ref{tab:cost}).
\end{itemize}

\section{Related Work}
\label{sec:related}

\paragraph{Low-bit quantization for reasoning models.}
Post-training quantization (PTQ) compresses LLMs via second-order weight compensation~\citep{gptq}, activation-aware scaling~\citep{smooth,awq}, or orthogonal rotations that suppress channel outliers for 4-bit inference~\citep{quip,quipsharp,quarot,spin,flat}. When applied to long-CoT reasoning models, standard PTQ can induce accuracy loss and token inflation~\citep{meets,hurts,lian,lotfi}. Recent methods incorporate behavioral alignment into W4A4 calibration~\citep{caq}, protect reasoning forks using trajectory sensitivity~\citep{fisherquant}, or use quantization-aware distillation with teacher-guided agent corrections~\citep{steerdistill}. Our approach keeps the backbone frozen and jointly learns a reasoning-direction weight update and the W4A4 rotation using boundary-level teacher distributions.

\paragraph{Activation steering and reasoning control.}
Representation engineering and activation steering modulate LLM behaviors by adding directions to intermediate hidden states~\citep{actadd,caa,repe}. In reasoning models, boundary-level steering such as SEAL~\citep{seal} curbs overthinking~\citep{o1}. Related approaches use online steering on quantized models~\citep{tether,steeringcompression}, regulate token budgets, or exit early~\citep{budget,deer}. Affine input-dependent steering can also be absorbed offline into weights~\citep{waqs}. \method{} adapts a reasoning-direction update together with the quantization rotation under simulated A4 error, then delivers a standard W4A4 checkpoint whose behavior requires no runtime steering configuration.

\section{Preliminaries}
\label{sec:prelim}

\paragraph{Rotation-based W4A4 quantization.}
Rotation-based PTQ~\citep{quarot,spin} disperses outliers before quantizing weights and activations to 4 bits. An orthogonal matrix $\rmat_1\in\R^{d\times d}$ rotates the residual stream. Right-multiplying input projections by $\rmat_1$ and left-multiplying output projections by $\rmat_1^\top$ preserves the full-precision function. For MLP down-projections $\W\in\R^{d\times p}$, a block Walsh--Hadamard transform $H\in\R^{p\times p}$ smooths activations in blocks of 128. SpinQuant learns $\rmat_1$ with 16-bit weights and simulated 4-bit activations (W16A4), using a straight-through estimator. It then fuses the rotation and quantizes weights sequentially with GPTQ~\citep{gptq}.

\paragraph{Reasoning-boundary activation steering.}
We treat paragraph breaks inside the thinking span as boundaries. Following SEAL~\citep{seal}, let $v$ denote the mean hidden state for boundaries preceding reflection or a change of approach minus the mean for execution. We write $\uvec=v/\|v\|_2$ and steer a boundary state $h$ by subtracting $\gamma\uvec$. The teacher uses this intervention offline. The exported student has no access to boundary labels.

\section{Motivation}
\label{sec:motivation}

Does W4A4 prolong reasoning? Can hidden states signal when a model is about to reconsider a step?

\subsection{Motivation 1: Low-bit Quantization Inflates Reasoning Length}
\label{sec:mot_quant}

\begin{figure}[!ht]
  \centering
  \includegraphics[width=\columnwidth]{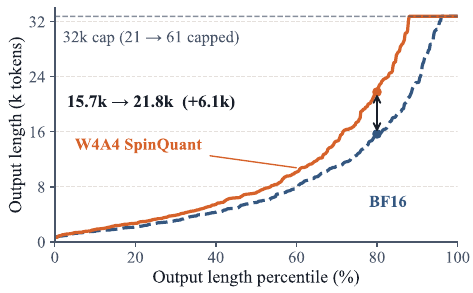}
  \caption{\textbf{Output length on MATH-500.} Each curve ranks all 500 Qwen3.5-4B outputs by length. At the 80th percentile, W4A4 adds 6,084 tokens.}
  \label{fig:length}
\end{figure}

On MATH-500, W4A4 SpinQuant increases mean output length by $26.2\%$ on 4B and $42.8\%$ on 9B, while strict accuracy drops by 9.4 and 9.8 percentage points, respectively (Table~\ref{tab:main}). The number of outputs reaching the 32,768-token cap rises from 21 to 61 on 4B ($2.9\times$) and from 14 to 63 on 9B ($4.5\times$). On 4B, the 80th percentile rises from $15{,}685$ to $21{,}769$ tokens (Figure~\ref{fig:length}).

\paragraph{Repeated verification.}
On MATH-500, the 4B model says “Wait” an average of $20.4$ times per BF16 thinking span. This count rises $5.5\times$ under W4A4 SpinQuant. Even after accounting for longer traces, the rate rises from $2.39$ to $10.19$ occurrences per 1,000 thinking tokens (Figure~\ref{fig:mechanism}).

\paragraph{Insight 1.}
Reconstruction alone assigns no cost to reopening a solved step. We keep supervision on the original derivation but change the target at each paragraph break to the next-token distribution of a BF16 teacher steered away from repeated verification.

\subsection{Motivation 2: Geometry of Reasoning Boundaries}
\label{sec:mot_geometry}

Can a paragraph boundary predict the role of the next step? Following SEAL~\citep{seal}, we distinguish \emph{Execution} (advancing a derivation), \emph{Reflection} (checking it), and \emph{Transition} (switching approach). We extract BF16 residual states after each of the 32 Qwen3.5-9B blocks on 100 calibration prefixes. Omitting terminal boundaries with no following paragraph leaves 1,264 execution, 62 reflection, and 8 transition boundaries per layer.

We split prefixes into five folds, keeping all boundaries of a trace together. At each layer, we estimate $\uvec$ on four folds and score held-out boundaries by $h^\top\uvec$ to distinguish reflection or transition from execution.

\begin{figure}[!ht]
  \centering
  \includegraphics[width=\columnwidth]{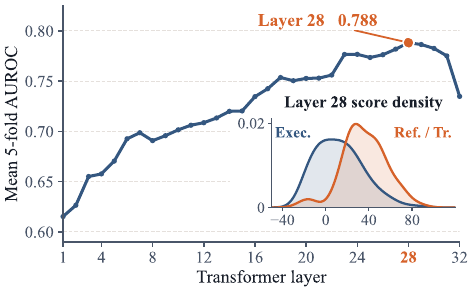}
  \caption{\textbf{Reflection signals in Qwen3.5-9B.} Each point averages five held-out AUROCs. The inset shows layer 28 score densities for execution (blue) and reflection or transition (orange).}
  \label{fig:layer_scan}
\end{figure}

\begin{figure*}[t]
  \centering
  \includegraphics[width=\textwidth]{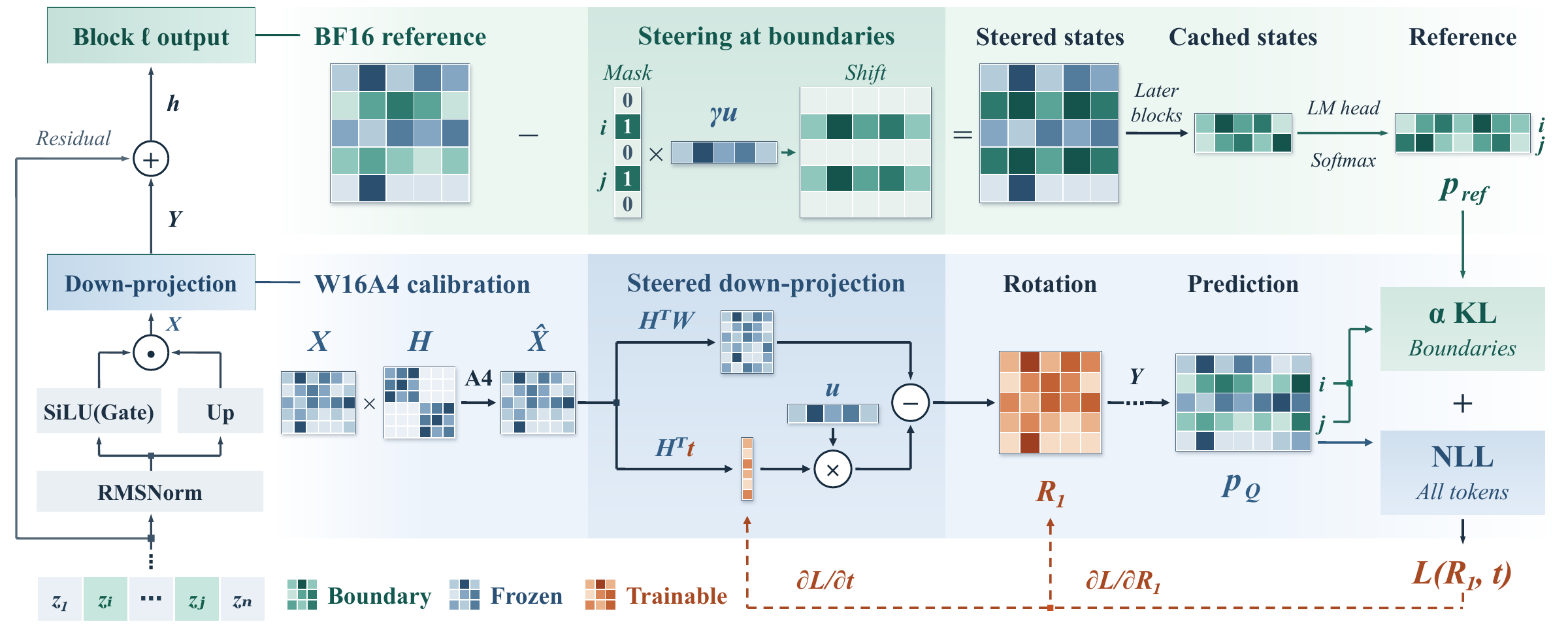}
  \caption{\textbf{ConciseQuant teacher guidance and joint calibration.} A frozen BF16 teacher shifts boundary states and provides $p_{\mathrm{ref}}$. A W16A4 student jointly learns $R_1$ and a rank-one update $\uvec\tvec^\top$ using prefix NLL and boundary KL. The learned parameters are fused before sequential W4A4 GPTQ, so the exported model has no online steering module.}
  \label{fig:method}
\end{figure*}

In Figure~\ref{fig:layer_scan}, mean area under the ROC curve (AUROC) rises from $0.615$ at layer 1 to a peak of $0.788$ at layer 28, close to $0.786$ at layer 29. At layer 28, reflection and transition tend to score higher than execution, but the distributions overlap.

\paragraph{Insight 2.}
The separation suggests a single reflection direction $\uvec$. The overlap suggests varying the strength continuously with the input. Section~\ref{sec:method_rank1} implements this idea with the scalar $\tvec^\top x$. We intervene late in all three networks, at block 28 of 32 on 4B and 9B ($87.5\%$ depth) and block 60 of 64 on 27B ($93.8\%$). The layer scan in Figure~\ref{fig:layer_scan} covers 9B only.

\section{\method{}}
\label{sec:method}

During calibration, the teacher intervenes at paragraph breaks. To reproduce this behavior without a boundary detector, we edit one projection and learn the edit together with the quantization rotation (Figure~\ref{fig:method} and Algorithm~\ref{alg:joint}).

\subsection{From Behavior-Aware Objective to Fusable Rank-1 Steering}
\label{sec:method_rank1}

\paragraph{Changing the target.}
We use column vectors and stack input examples as rows of $X$. We store $\W\in\R^{d\times p}$, so a batch maps to $X\W^\top$. The right multiplier labeled $W$ in Figure~\ref{fig:method} is thus $\W^\top$ in our notation. Given a set of admissible quantized weights $\mathcal Q$, GPTQ~\citep{gptq} approximates
\begin{equation}
  \min_{Q\in\mathcal Q}\|XQ^\top-X\W^\top\|_F^2 .
\end{equation}
We keep GPTQ for the final quantization step. During calibration, we specify which predictions to preserve and where to discourage repeated verification. For a prefix $z_{1:n}$ with boundary indices $B$, let $p_i$ be the student's next-token distribution and $p_i^{\rm ref}$ the steered BF16 distribution. We use
\begin{align}
  \mathcal L_{\rm NLL} &=-\frac{1}{n-1}\sum_{i=1}^{n-1}\log p_i(z_{i+1}),\\
  \mathcal L_{\rm KL} &=\frac{1}{|B|}\sum_{i\in B}D_{\rm KL}(p_i^{\rm ref}\|p_i),\\
  \mathcal L &=\mathcal L_{\rm NLL}+\alpha\mathcal L_{\rm KL}.
\end{align}
NLL anchors predictions to the original trace. KL guides the next step at boundaries, including a terminal split where no next token is observed.

\paragraph{Complementary roles of rotation and steering.}
Compensating rotations cancel in full precision because $\rmat_1^\top\rmat_1=I$. They change which activations incur rounding or clipping error, but cannot directly subtract a reflection component from the full-precision output. Steering supplies this direct change through the MLP down-projection, whose output is added to the residual stream.

\paragraph{From a boundary intervention to weights.}
Consider the block-28 MLP down-projection in Qwen3.5-9B. Here $p=12{,}288$, $d=4{,}096$, $X\in\R^{n\times p}$ and $\uvec\in\R^d$. Let $b\in\R^n$ have entries $\gamma$ at boundaries and zero elsewhere. The intervention changes the local target to
\begin{equation}
  Y_{\rm target}=X\W^\top-b\uvec^\top .
\end{equation}
Predicting $b$ from the current activation, $X\tvec\approx b$ with $\tvec\in\R^p$, removes the need to detect boundaries online. Factoring out $X$ gives
\begin{align}
 Y_{\rm target}&\approx X\W^\top-(X\tvec)\uvec^\top\nonumber\\
 &=X(\W^\top-\tvec\uvec^\top),\\
 \W_{\rm new}&=\W-\uvec\tvec^\top.\label{eq:fuse}
\end{align}
Only the strength prediction is approximate. For any learned $\tvec$, absorbing the rank-one term into the weight is algebraically exact before rounding.

\subsection{Joint Rotation--Steering Optimization and W4A4 Export}
\label{sec:method_joint}

\paragraph{Learning from next-token predictions.}
The approximation $X\tvec\approx b$ determines the form of the update. To learn its strength, we backpropagate the prefix and boundary losses through the subsequent blocks. This accounts for how the intervention changes the final vocabulary distribution under activation quantization. We start from the SpinQuant rotation and set $\tvec=\mathbf{0}$, so the initial student has no steering effect.

\paragraph{Teacher and calibration data.}
For 9B, we estimate $v$ from 1,000 unsteered BF16 math trajectories. We select 256 prefixes for GPTQ and use the first 100 for optimization. At their 1,434 boundaries, the frozen teacher applies $h'=h-3v$ ($\gamma=3\|v\|_2$) after block 28. We cache final hidden states offline and recover $p_i^{\rm ref}$ through the frozen output head as needed.

\paragraph{Joint updates.}
We keep $\W$ and $\uvec$ fixed and simulate dynamic 4-bit activation quantization with 16-bit weights. Denote quantization followed by dequantization by $A_4$. The effective input in the original coordinates is $A_4(XH)H^\top$. We solve
\begin{equation}
 \min_{\rmat_1,\tvec}\ \mathcal L_{\rm NLL}+\alpha\mathcal L_{\rm KL}
 \quad\text{s.t.}\quad \rmat_1^\top\rmat_1=I .
\end{equation}
Adam adapts the strength predictor to quantized inputs. Stiefel SGD-G updates the SpinQuant rotation as the edited representation changes. We run 100 updates and select the checkpoint with the lowest NLL on the final eight prefixes (Appendix~\ref{app:controls}).

\begin{algorithm}[t]
\caption{Joint calibration of Qwen3.5-9B}
\label{alg:joint}
\normalsize
\algrenewcommand\algorithmicindent{1em}
\algrenewcommand\algorithmicrequire{\textbf{Input:}}
\algrenewcommand\algorithmicensure{\textbf{Output:}}
\begin{algorithmic}[1]
\Require Frozen BF16 model, 1,000 trajectories, 256 calibration prefixes, SpinQuant~$\rmat_1$
\Ensure Marlin-packed W4A4 checkpoint
\Statex \textcolor[HTML]{228B22}{// Step 1: Prepare the teacher targets}
\State Estimate $v$ and set $\uvec \gets v/\|v\|_2$
\State At each split after block 28, set $h\gets h-3v$
\State Cache the teacher's final hidden states
\Statex \textcolor[HTML]{228B22}{// Step 2: Jointly calibrate under W16A4}
\State Set $\tvec\gets\mathbf{0}$ and freeze $\W$ and $\uvec$
\For{$s=1,\ldots,100$}
  \State Run prefix $s$ with $\W_{\rm new}=\W-\uvec\tvec^\top$
  \State Compute $\mathcal L_{\rm NLL}+\alpha\mathcal L_{\rm KL}$
  \State Update $\tvec$ with Adam and $\rmat_1$ with SGD-G
  \State Evaluate validation NLL every 10 steps
\EndFor
\Statex \textcolor[HTML]{228B22}{// Step 3: Fuse and quantize offline}
\State Restore $(\rmat_1,\tvec)$ with lowest validation NLL
\State Fuse $\W_{\rm export}\gets\rmat_1^\top(\W-\uvec\tvec^\top)H$
\State Run sequential GPTQ on all 256 prefixes
\State \Return the model with packed INT4 weights
\end{algorithmic}
\end{algorithm}

\paragraph{Offline fusion.}
With the residual rotation and block Hadamard transform, the stored projection becomes
\begin{equation}
 \W_{\rm export}=\rmat_1^\top(\W-\uvec\tvec^\top)H.
\end{equation}
We fold compatible rotations into the remaining weights and run sequential GPTQ. The exported checkpoint uses the same dynamic A4 path and Marlin INT4 layout as SpinQuant. No separate rank-one operation, steering hook, or decoding change remains.

\section{Experiments}
\subsection{Experimental Setup}

We evaluate Qwen3.5-4B~\citep{qwen4}, Qwen3.5-9B~\citep{qwen}, and Qwen3.8-27B~\citep{qwen27} on MATH-500~\citep{math500}, AIME24, AIME25, AMC23, and GSM8K~\citep{gsm}. Each W4A4 model runs in vLLM~\citep{vllm} with a 32,768-token output cap, temperature 1, top-$p$ 0.95, top-$k$ 20, and presence penalty 1.5.

We use BF16 as the reference and compare two W4A4 models, SpinQuant and \method{}. Both use the same inference operations. We count a request as correct only if the model closes its thinking span with \closemark{} and the final answer passes verification. Length includes every output token, even on failed requests. For Table~\ref{tab:main}, we use seed 1234 for MATH-500 and GSM8K and pool three seeds for AIME24, AIME25 and AMC23 (Appendix~\ref{app:seeds}).

\subsection{Main Results}

\begin{table*}[t]
\ctable{2.8pt}
\resizebox{\textwidth}{!}{%
\begin{tabular}{l *{6}{rr}}
\toprule
& \multicolumn{2}{c}{MATH-500} & \multicolumn{2}{c}{AIME24} & \multicolumn{2}{c}{AIME25} & \multicolumn{2}{c}{AMC23} & \multicolumn{2}{c}{GSM8K} & \multicolumn{2}{c}{\textbf{Avg.}}\\
\cmidrule(lr){2-3}\cmidrule(lr){4-5}\cmidrule(lr){6-7}\cmidrule(lr){8-9}\cmidrule(lr){10-11}\cmidrule(l){12-13}
Method & Acc. \up & Tokens \dn & Acc. \up & Tokens \dn & Acc. \up & Tokens \dn & Acc. \up & Tokens \dn & Acc. \up & Tokens \dn & Acc. \up & Tokens \dn \\
\midrule\secrow \multicolumn{13}{l}{\textbf{Qwen3.5-4B}} \\
BF16 & 95.2 & 9,270 & 58.9 & 25,292 & 46.7 & 25,913 & 91.7 & 14,823 & 96.1 & 2,473 & 77.7 & 15,554 \\
SpinQuant & 85.8 & 11,701 & 25.6 & 29,548 & 31.1 & 28,545 & 70.0 & 19,782 & 94.3 & 3,696 & 61.4 & 18,654 \\
\oursrow \textbf{\method{}} & \textbf{94.0} & \textbf{7,774} & \textbf{45.6} & \textbf{23,352} & \textbf{46.7} & \textbf{24,684} & \textbf{86.7} & \textbf{14,133} & \textbf{94.6} & \textbf{2,203} & \textbf{73.5} & \textbf{14,429} \\
\midrule\secrow \multicolumn{13}{l}{\textbf{Qwen3.5-9B}} \\
BF16 & 96.8 & 8,744 & 67.8 & 23,827 & 55.6 & 25,325 & 96.7 & 14,148 & 96.2 & 2,952 & 82.6 & 14,999 \\
SpinQuant & 87.0 & 12,485 & 31.1 & 28,389 & 33.3 & 28,454 & 71.7 & 20,572 & \textbf{95.0} & 5,153 & 63.6 & 19,011 \\
\oursrow \textbf{\method{}} & \textbf{94.2} & \textbf{7,946} & \textbf{47.8} & \textbf{22,439} & \textbf{46.7} & \textbf{23,786} & \textbf{89.2} & \textbf{13,185} & \textbf{95.0} & \textbf{3,324} & \textbf{74.6} & \textbf{14,136} \\
\midrule\secrow \multicolumn{13}{l}{\textbf{Qwen3.8-27B}} \\
BF16 & 98.6 & 2,084 & 88.9 & 13,157 & 81.1 & 15,156 & 99.2 & 3,140 & 97.2 & 485 & 93.0 & 6,805 \\
SpinQuant & \textbf{98.4} & 2,663 & 82.2 & 15,123 & 70.0 & 16,430 & \textbf{99.2} & 3,979 & \textbf{96.8} & 553 & 89.3 & 7,750 \\
\oursrow \textbf{\method{}} & 98.0 & \textbf{1,878} & \textbf{85.6} & \textbf{11,438} & \textbf{81.1} & \textbf{12,642} & 98.3 & \textbf{2,985} & 96.6 & \textbf{493} & \textbf{91.9} & \textbf{5,887} \\
\bottomrule
\end{tabular}}
\caption{\textbf{Strict accuracy (\%) and mean output tokens.} Avg. gives equal weight to all five benchmarks before rounding. AIME and AMC pool three seeds (Table~\ref{tab:seeds}). Bold marks the best W4A4 result for each model and metric.}
\label{tab:main}
\end{table*}

\paragraph{Recovering accuracy as outputs shorten.}
On MATH-500, \method{} reduces the number of capped outputs from 61 to 16 on 4B and from 63 to 18 on 9B. Accuracy rises from $85.8\%$ to $94.0\%$ and from $87.0\%$ to $94.2\%$, respectively (Table~\ref{tab:main}). Both models generate shorter answers on average than their BF16 counterparts.

The same pattern appears on competition tasks. On 4B, AIME24 accuracy rises from $25.6\%$ to $45.6\%$. On 9B, AMC23 accuracy rises from $71.7\%$ to $89.2\%$. On 27B, \method{} solves three more AIME24 requests and ten more AIME25 requests than SpinQuant. On AIME25, this brings accuracy from $70.0\%$ to the BF16 score of $81.1\%$ (73/90), with $16.6\%$ fewer tokens than BF16 (12,642 vs.\ 15,156).

\paragraph{Shorter traces near the accuracy ceiling.}
When SpinQuant already solves almost every problem, the main gain is shorter generation. On 27B, SpinQuant scores $98.4\%$ on MATH-500, $99.2\%$ on AMC23 and $96.8\%$ on GSM8K. \method{} shortens outputs by $10.8\%$--$29.5\%$ with accuracy decreases below one percentage point on each task. On GSM8K, 4B gains four correct answers and 9B matches SpinQuant at 1,253 of 1,319.

\begin{table}[t]
\ctable{2.7pt}
\resizebox{\columnwidth}{!}{%
\begin{tabular}{l*{3}{rr}}
\toprule
& \multicolumn{2}{c}{BF16} & \multicolumn{2}{c}{SpinQuant} & \multicolumn{2}{c}{\method{}}\\
\cmidrule(lr){2-3}\cmidrule(lr){4-5}\cmidrule(l){6-7}
Task & Acc. \up & Tokens \dn & Acc. \up & Tokens \dn & Acc. \up & Tokens \dn \\
\midrule\secrow \multicolumn{7}{l}{\textbf{W4A8}} \\
MATH-500 & 96.8 & 8,744 & 94.8 & 9,232 & \textbf{97.6} & \textbf{6,607} \\
AIME24 & 67.8 & 23,827 & 61.1 & 23,933 & \textbf{74.4} & \textbf{18,850} \\
AIME25 & 55.6 & 25,325 & 55.6 & 25,028 & \textbf{71.1} & \textbf{21,066} \\
AMC23 & 96.7 & 14,148 & 92.5 & 14,777 & \textbf{98.3} & \textbf{10,032} \\
GSM8K & 96.2 & 2,952 & \textbf{96.5} & 3,498 & 96.4 & \textbf{2,704} \\
\cmidrule{1-7}\textbf{Avg.} & 82.6 & 14,999 & 80.1 & 15,294 & \textbf{87.6} & \textbf{11,852} \\
\midrule\secrow \multicolumn{7}{l}{\textbf{W8A8}} \\
MATH-500 & 96.8 & 8,744 & 97.2 & 8,821 & \textbf{98.4} & \textbf{6,481} \\
AIME24 & 67.8 & 23,827 & 73.3 & 22,459 & \textbf{75.6} & \textbf{19,263} \\
AIME25 & 55.6 & 25,325 & 61.1 & 24,067 & \textbf{76.7} & \textbf{21,065} \\
AMC23 & 96.7 & 14,148 & 93.3 & 14,067 & \textbf{100.0} & \textbf{10,026} \\
GSM8K & 96.2 & 2,952 & 96.1 & 3,054 & \textbf{96.7} & \textbf{2,383} \\
\cmidrule{1-7}\textbf{Avg.} & 82.6 & 14,999 & 84.2 & 14,494 & \textbf{89.5} & \textbf{11,844} \\
\bottomrule
\end{tabular}}
\caption{\textbf{Qwen3.5-9B with 8-bit activations.} Strict accuracy (\%) and mean output tokens. Avg. gives each task equal weight. We pool three seeds on AIME24, AIME25 and AMC23 (Table~\ref{tab:a8seeds}) and use seed 1234 on MATH-500 and GSM8K, matching Table~\ref{tab:main}. Bold marks the better quantized result.}
\label{tab:bitwidth}
\end{table}

\paragraph{Higher bit widths.}
On 9B, \method{} produces shorter outputs than SpinQuant on all five tasks (Table~\ref{tab:bitwidth}). Mean length falls by $22.5\%$ at W4A8 and $18.3\%$ at W8A8. Accuracy rises in nine of ten comparisons, including $100.0\%$ (120/120) on AMC23 at W8A8. At W4A8, mean accuracy rises from $80.1\%$ to $87.6\%$ despite two fewer correct answers on GSM8K out of 1,319.

At W4A8, \method{} solves 12 more AIME24 and 14 more AIME25 requests out of 90 each, with shorter outputs and more correct answers at every seed. At W8A8, the AIME25 gain is again 14, while AIME24 gains vary by seed ($+2,+2,-2$ correct answers).

\subsection{Ablations and Hyperparameter Sensitivity}
\label{sec:ablation}

\begin{table}[!t]
\ctable{5pt}
\resizebox{\columnwidth}{!}{%
\begin{tabular}{lrrrr}
\toprule
Updated & $\alpha$ & Acc. (\%) \up & Tokens \dn & Capped \dn\\
\midrule
\secrow \multicolumn{5}{l}{\textbf{(a) Trainable parameters} \enspace ($\uvec$ from 1,000 traces)}\\
$\rmat_1$ only & 1 & 88.6 & 12,399 & 53 \\
$\tvec$ only & 1 & 93.0 & 7,349 & 11 \\
\oursrow $\rmat_1$ and $\tvec$ & 1 & 94.2 & 7,946 & 18 \\
\midrule
\secrow \multicolumn{5}{l}{\textbf{(b) Boundary KL weight} \enspace ($\uvec$ from 100 prefixes)}\\
$\rmat_1$ and $\tvec$ & 0.25 & 95.0 & 7,527 & 14 \\
$\rmat_1$ and $\tvec$ & 0.5 & 94.2 & 8,055 & 13 \\
$\rmat_1$ and $\tvec$ & 1 & 92.8 & 7,685 & 13 \\
$\rmat_1$ and $\tvec$ & 2 & 93.6 & 7,741 & 15 \\
\bottomrule
\end{tabular}}
\caption{\textbf{W4A4 ablations on 9B MATH-500.} All runs optimize on the same 100 prefixes. Orange marks the main configuration. Capped counts 32,768-token outputs.}
\label{tab:ablation}
\end{table}

\paragraph{Rotation and steering.}
We vary which parameters receive gradients (Table~\ref{tab:ablation}a). All runs start from the same SpinQuant rotation and $\tvec=\mathbf{0}$, with identical teacher targets, 100 W16A4 updates, checkpoint selection and W4A4 export.

Updating only $\rmat_1$ barely changes mean length relative to SpinQuant (12,399 vs.\ 12,485 tokens). Also learning $\tvec$ cuts length by $35.9\%$ and raises accuracy by 5.6 points over updating $\rmat_1$ alone. Learning only $\tvec$ gives the shortest outputs and fewest truncations. Adapting $\rmat_1$ alongside $\tvec$ gives the highest accuracy, solving six more problems at a cost of 597 extra tokens per response.

\paragraph{Sensitivity to the boundary KL weight.}
We vary $\alpha$ from $0.25$ to $2$ with both parameters trainable (Table~\ref{tab:ablation}b). Here the same 100 prefixes determine $\uvec$ and the teacher targets for all four runs. Accuracy ranges from $92.8\%$ to $95.0\%$ and mean length from 7,527 to 8,055 tokens. All settings save at least $35\%$ over SpinQuant, with no monotonic trend in length. We use $\alpha=1$ in the main experiments.

\subsection{Generation Cost and Paired Outcomes}

\begin{table}[t]
\ctable{2.7pt}
\resizebox{\columnwidth}{!}{%
\begin{tabular}{llrrrrr}
\toprule
Size & Method & MATH & AIME24 & AIME25 & AMC & GSM\\
\midrule
4B & SpinQuant & 13,637 & 115,623 & 91,751 & 28,259 & 3,918 \\
 & \method{} & 8,271 & 51,261 & 52,895 & 16,307 & 2,328 \\
 & Saved & 39.4\% & 55.7\% & 42.3\% & 42.3\% & 40.6\% \\
\midrule
9B & SpinQuant & 14,351 & 91,249 & 85,362 & 28,706 & 5,424 \\
 & \method{} & 8,436 & 46,966 & 50,970 & 14,787 & 3,499 \\
 & Saved & 41.2\% & 48.5\% & 40.3\% & 48.5\% & 35.5\% \\
\midrule
27B & SpinQuant & 2,707 & 18,393 & 23,471 & 4,013 & 571 \\
 & \method{} & 1,917 & 13,370 & 15,586 & 3,036 & 511 \\
 & Saved & 29.2\% & 27.3\% & 33.6\% & 24.4\% & 10.6\% \\
\bottomrule
\end{tabular}}
\caption{\textbf{Generated tokens per correct answer.} We divide total tokens by total correct requests. Savings are relative to SpinQuant and use unrounded totals.}
\label{tab:cost}
\end{table}

\begin{figure}[t]
\centering
\includegraphics[width=\columnwidth]{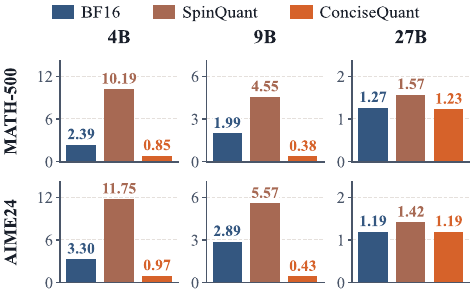}
\caption{\textbf{“Wait” occurrences per 1,000 thinking tokens.} Each column uses the same scale for both tasks. We count whole words regardless of case and pool thinking tokens across all requests at seed 1234.}
\label{fig:mechanism}
\end{figure}

\paragraph{Cost per solved problem.}
We divide total generated tokens, including failed attempts, by the number of strictly correct answers. This cost falls in all 15 W4A4 comparisons (Table~\ref{tab:cost}), from 115,623 to 51,261 tokens on 4B AIME24 ($55.7\%$ saved) and from 571 to 511 on 27B GSM8K ($10.6\%$ saved).

\paragraph{Shorter solutions to the same problems.}
On the 422 MATH-500 problems that both W4A4 models solve at 4B, mean length falls from 8,449 tokens with SpinQuant to 5,497 with \method{}. On the 429 shared successes on 9B, it falls from 9,520 to 5,974. At W4A8 on 9B, we pair responses by problem and seed. For the 54 shared successes on AIME24 and 47 on AIME25, mean length falls by $26.1\%$ and $26.6\%$, respectively.

\paragraph{Frequency of “Wait”.}
For W4A4, we count “Wait” in the text before \closemark{} and re-tokenize each span with the model's tokenizer. On both MATH-500 and AIME24, \method{} reduces the rate by about $92\%$ relative to SpinQuant on 4B and 9B (Figure~\ref{fig:mechanism}). On 27B, SpinQuant starts closer to BF16. The reductions are $21.9\%$ on MATH-500 and $15.7\%$ on AIME24, bringing both rates close to BF16. The cue captures a change in wording but cannot tell us whether a specific check was useful.

\section{Conclusion}
Quantization gives us a choice of which reasoning behaviors to preserve. \method{} follows the original derivation while learning from a steered BF16 teacher at paragraph breaks. Jointly calibrating a rank-one update and a rotation embeds this guidance in W4A4 weights. Across all 15 comparisons from 4B to 27B, the models use $10.6\%$--$55.7\%$ fewer tokens per correct answer than SpinQuant with no runtime steering overhead.

\section*{Limitations}
We study mathematical reasoning and measure generation cost in tokens. Wall-clock savings depend on prefill, batching and memory allocation. MATH-500 informed exploratory design choices. Both MATH-500 and GSM8K use one decoding seed. The small accuracy losses on three 27B tasks show that shorter outputs can come at a cost. Our layer analysis covers 100 prefixes on 9B, with only 70 reflection or transition boundaries. The projection captures a tendency to reconsider a step, whose usefulness depends on the problem.

\appendix
\section{Calibration and Reproducibility}
\label{app:controls}

\paragraph{Schedule.}
We use 256 math prefixes of at most 2,048 tokens. The first 100 supply one training step each, with 1,232 boundaries on 4B, 1,434 on 9B and 1,186 on 27B. Every ten steps we evaluate NLL on up to 512 tokens from each of the last eight prefixes, held out from gradient updates. Adam uses learning rate 0.01 for $\tvec$. Stiefel SGD-G uses 0.15 and momentum 0.9 for $\rmat_1$. Both rates follow cosine decay. The default KL weight is $\alpha=1$. We use block-128 Hadamard transforms and group-128 INT4 export. For W4A4 on 9B, the starting rotation is the step-50 SpinQuant checkpoint and validation NLL selects step 30 for \method{}.

\paragraph{Representation diagnostic.}
We use the same five prefix splits at every layer. In each fold, we normalize the difference of the two 4,096-dimensional training means. We estimate the export direction separately. Layer 28 AUROCs range from $0.698$ to $0.878$. The inset pools the 1,334 held-out scores and fits a unit-area Gaussian kernel density to each class with bandwidth 8 in score units.

\newpage 
\paragraph{Evaluation.}
For Qwen3.5-9B on MATH-500 at W4A4, the KV cache allocation was 20 GiB for SpinQuant and 12 GiB for \method{}. All three runs in Table~\ref{tab:ablation}a use 12 GiB. In Table~\ref{tab:ablation}b, the $\alpha=1$ run uses 12 GiB and the other three use 9 GiB. Cache size can affect batching, so small differences warrant replication under identical scheduling conditions.

\paragraph{8-bit activations.}
For Table~\ref{tab:bitwidth}, we calibrate both methods at W16A8. We export each selected checkpoint (step 90 for SpinQuant and step 80 for \method{}) to both INT4 and INT8 weights in groups of 128. At inference, we dynamically quantize activations to INT8 in groups of 128 and dequantize to BF16 for matrix multiplication. Sampling and the output cap match W4A4. Both methods use 12 GiB of KV cache on MATH-500 and AMC23. On AIME and GSM8K, cache capacity varies with available GPU memory and may affect scheduling.

\onecolumn
\section{Competition Results by Seed}
\label{app:seeds}
Tables~\ref{tab:seeds} and~\ref{tab:a8seeds} give the individual runs pooled in Tables~\ref{tab:main} and~\ref{tab:bitwidth}, respectively. Each seed uses the same questions. We pool all requests within each benchmark before calculating accuracy and mean length.

\begin{table}[!ht]
\ctable{6pt}\renewcommand{\arraystretch}{1.04}
\begin{tabular}{llr*{3}{rr}}
\toprule
&&&\multicolumn{2}{c}{BF16}&\multicolumn{2}{c}{SpinQuant}&\multicolumn{2}{c}{\method{}}\\
\cmidrule(lr){4-5}\cmidrule(lr){6-7}\cmidrule(lr){8-9}
Size & Task & Seed & Acc. \up & Tokens \dn & Acc. \up & Tokens \dn & Acc. \up & Tokens \dn\\
\midrule
4B & AIME24 & 1234 & 56.7 & 24,758 & 26.7 & 29,663 & 46.7 & 22,420 \\
 &  & 2468 & 63.3 & 25,564 & 23.3 & 29,762 & 46.7 & 24,070 \\
 &  & 3692 & 56.7 & 25,555 & 26.7 & 29,219 & 43.3 & 23,567 \\
\midrule
4B & AIME25 & 1234 & 46.7 & 26,356 & 33.3 & 28,403 & 46.7 & 25,124 \\
 &  & 2468 & 46.7 & 25,700 & 23.3 & 29,469 & 53.3 & 23,801 \\
 &  & 3692 & 46.7 & 25,684 & 36.7 & 27,763 & 40.0 & 25,128 \\
\midrule
4B & AMC23 & 1234 & 90.0 & 14,713 & 80.0 & 18,786 & 85.0 & 13,779 \\
 &  & 2468 & 95.0 & 14,629 & 65.0 & 20,083 & 87.5 & 14,619 \\
 &  & 3692 & 90.0 & 15,127 & 65.0 & 20,476 & 87.5 & 14,001 \\
\midrule
9B & AIME24 & 1234 & 66.7 & 23,699 & 33.3 & 27,428 & 50.0 & 22,738 \\
 &  & 2468 & 66.7 & 23,964 & 33.3 & 28,492 & 40.0 & 23,287 \\
 &  & 3692 & 70.0 & 23,818 & 26.7 & 29,246 & 53.3 & 21,294 \\
\midrule
9B & AIME25 & 1234 & 53.3 & 26,097 & 30.0 & 29,334 & 46.7 & 23,763 \\
 &  & 2468 & 60.0 & 24,284 & 36.7 & 28,034 & 50.0 & 24,775 \\
 &  & 3692 & 53.3 & 25,594 & 33.3 & 27,994 & 43.3 & 22,821 \\
\midrule
9B & AMC23 & 1234 & 97.5 & 14,446 & 72.5 & 21,044 & 90.0 & 13,350 \\
 &  & 2468 & 97.5 & 14,379 & 65.0 & 20,749 & 87.5 & 13,660 \\
 &  & 3692 & 95.0 & 13,620 & 77.5 & 19,924 & 90.0 & 12,546 \\
\midrule
27B & AIME24 & 1234 & 90.0 & 13,167 & 73.3 & 15,728 & 86.7 & 10,875 \\
 &  & 2468 & 90.0 & 13,609 & 86.7 & 14,727 & 86.7 & 11,983 \\
 &  & 3692 & 86.7 & 12,695 & 86.7 & 14,916 & 83.3 & 11,457 \\
\midrule
27B & AIME25 & 1234 & 80.0 & 15,849 & 60.0 & 17,003 & 83.3 & 12,127 \\
 &  & 2468 & 80.0 & 15,392 & 66.7 & 17,255 & 86.7 & 12,411 \\
 &  & 3692 & 83.3 & 14,228 & 83.3 & 15,031 & 73.3 & 13,387 \\
\midrule
27B & AMC23 & 1234 & 97.5 & 3,249 & 100.0 & 4,195 & 100.0 & 3,043 \\
 &  & 2468 & 100.0 & 2,953 & 97.5 & 3,897 & 100.0 & 2,962 \\
 &  & 3692 & 100.0 & 3,219 & 100.0 & 3,847 & 95.0 & 2,950 \\
\bottomrule
\end{tabular}
\caption{\textbf{Strict accuracy (\%) and mean output tokens by seed.} Each AIME run contains 30 requests and each AMC23 run contains 40.}
\label{tab:seeds}
\end{table}

\begin{table}[!ht]
\ctable{5pt}
\begin{tabular*}{\textwidth}{@{\extracolsep{\fill}}lr*{4}{rr}@{}}
\toprule
&&\multicolumn{4}{c}{\textbf{W4A8}}&\multicolumn{4}{c}{\textbf{W8A8}}\\
\cmidrule(lr){3-6}\cmidrule(lr){7-10}
&&\multicolumn{2}{c}{SpinQuant}&\multicolumn{2}{c}{\method{}}&\multicolumn{2}{c}{SpinQuant}&\multicolumn{2}{c}{\method{}}\\
\cmidrule(lr){3-4}\cmidrule(lr){5-6}\cmidrule(lr){7-8}\cmidrule(lr){9-10}
Task & Seed & Acc. \up & Tokens \dn & Acc. \up & Tokens \dn & Acc. \up & Tokens \dn & Acc. \up & Tokens \dn\\
\midrule
AIME24 & 1234 & 63.3 & 24,973 & 73.3 & 18,096 & 66.7 & 23,806 & 73.3 & 19,735 \\
 & 2468 & 60.0 & 23,127 & 80.0 & 18,953 & 76.7 & 21,190 & 83.3 & 18,698 \\
 & 3692 & 60.0 & 23,698 & 70.0 & 19,501 & 76.7 & 22,382 & 70.0 & 19,356 \\
\midrule
AIME25 & 1234 & 56.7 & 25,022 & 70.0 & 21,229 & 66.7 & 23,338 & 70.0 & 21,896 \\
 & 2468 & 60.0 & 24,444 & 73.3 & 20,937 & 60.0 & 24,756 & 80.0 & 21,564 \\
 & 3692 & 50.0 & 25,619 & 70.0 & 21,030 & 56.7 & 24,108 & 80.0 & 19,735 \\
\midrule
AMC23 & 1234 & 95.0 & 14,165 & 97.5 & 9,712 & 90.0 & 14,386 & 100.0 & 10,028 \\
 & 2468 & 92.5 & 15,263 & 97.5 & 10,264 & 95.0 & 13,920 & 100.0 & 9,831 \\
 & 3692 & 90.0 & 14,904 & 100.0 & 10,121 & 95.0 & 13,893 & 100.0 & 10,220 \\
\bottomrule
\end{tabular*}
\caption{\textbf{Competition results by seed for Table~\ref{tab:bitwidth} (Qwen3.5-9B).} Each AIME run contains 30 requests and each AMC23 run contains 40. The 9B rows of Table~\ref{tab:seeds} give the shared BF16 reference.}
\label{tab:a8seeds}
\end{table}

\end{document}